\pdfoutput=1 
\documentclass[10pt,twocolumn,letterpaper]{article}

\usepackage[pagenumbers]{cvpr}
\usepackage[T1]{fontenc}
\usepackage[utf8]{inputenc}
\usepackage{microtype}

\definecolor{cvprblue}{rgb}{0.21,0.49,0.74}
\usepackage[pagebackref,breaklinks,colorlinks,allcolors=cvprblue]{hyperref}
\hypersetup{
  pdftitle={Real-time deep learning-based image synthesis for bronchoscopy},
  pdfauthor={Xinyuan Jiang, Marian Himstedt},
  pdfkeywords={bronchoscopy, image synthesis, depth estimation, real-time processing}
}

\title{Real-time deep learning-based image synthesis for bronchoscopy}

\author{Xinyuan Jiang \qquad Marian Himstedt\thanks{Corresponding author.}\\
Technical University of Applied Sciences L\"ubeck, Germany
}

\begin{document}
\maketitle

\begin{abstract}
The limited availability of real bronchoscopy data motivates the use of image synthesis methods for generating realistic training and simulation data from virtual endoscopic images. BronchoGAN has demonstrated promising potential for translating depth representations into realistic bronchoscopy images. However, its suitability for real-time applications remains unclear. This work aims to evaluate the real-time feasibility of BronchoGAN for bronchoscopy image synthesis. For this purpose, a video-based evaluation pipeline is implemented to analyze the influence of different Depth-Anything-V2 model variants on runtime performance and image quality. By focusing on the relationship between computational efficiency and visual quality, this study aims to identify suitable model configurations for interactive bronchoscopy applications.
\end{abstract}

\section{Introduction}
\label{sec:intro}
Deep learning–based image synthesis has shown promising potential for bronchoscopy applications such as navigation, training, and image-guided interventions. However, modern image translation approaches typically require large amounts of annotated real-world data, while the availability of bronchoscopy videos remains limited due to ethical and practical constraints.

To address this limitation, virtual bronchoscopy sequences can be generated from large-scale thoracic CT datasets. Although such virtual data provide extensive anatomical coverage, a substantial domain gap exists between virtual and real bronchoscopy images. BronchoGAN~\cite{soliman2025bronchogan} was proposed to bridge this gap by translating virtual bronchoscopy renderings into realistic endoscopic images using depth maps as an intermediate representation. While previous work demonstrated promising image quality, its suitability for real-time applications has not yet been systematically investigated~\cite{isola2017pix2pix,wang2018pix2pixhd}.

This paper presents a runtime-oriented evaluation of BronchoGAN for real-time bronchoscopy image synthesis. Different Depth-Anything-V2~\cite{yang2024depthanythingv2} variants are evaluated with respect to image quality and computational performance. The results provide insights into the trade-off between visual quality and runtime efficiency and identify the primary bottlenecks affecting real-time deployment.

\section{Material and Methods}
\label{sec:method}
\subsection{Overall pipeline}
\begin{figure*}[t]
  \centering
  \includegraphics[width=0.92\textwidth]{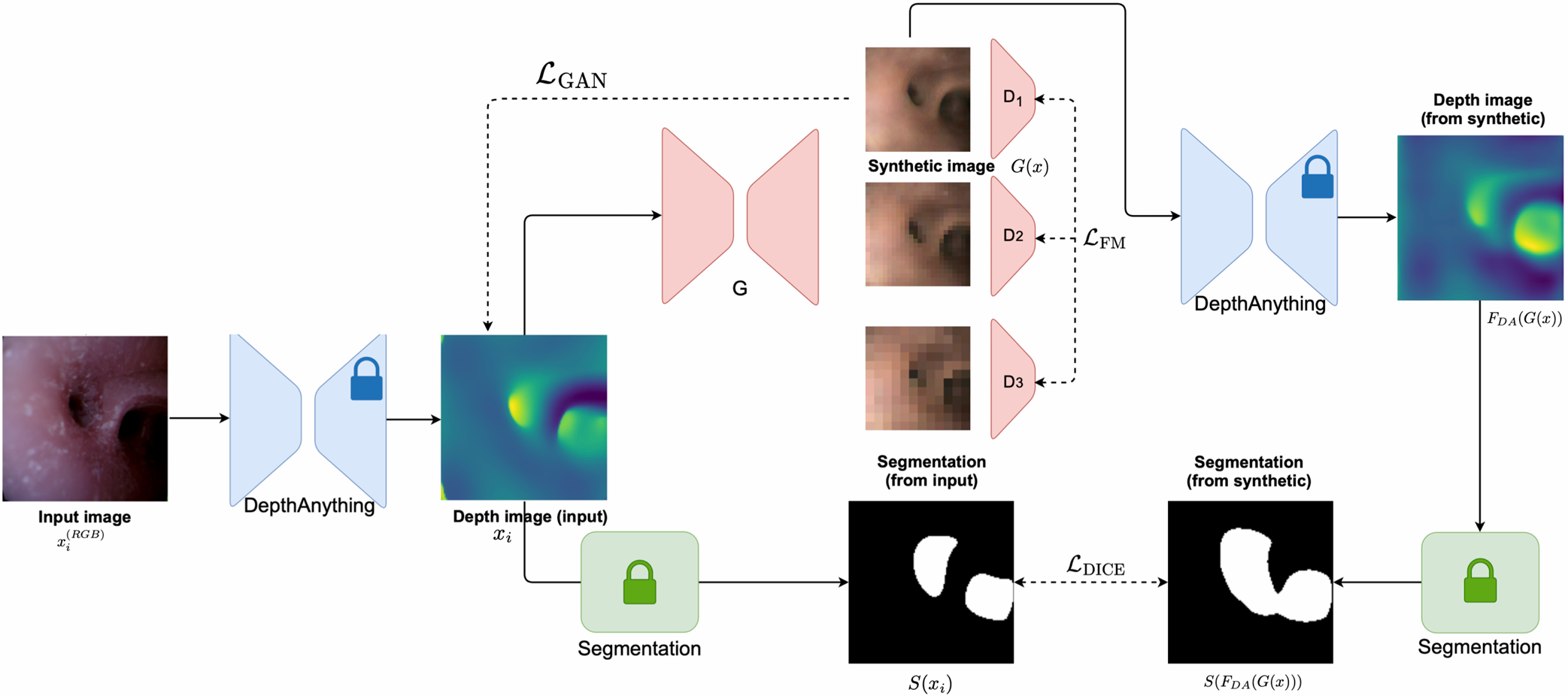}
  \caption{\textbf{Overview of the BronchoGAN framework} (adapted from~\cite{soliman2025bronchogan}).}
  \label{img:pipeline}
\end{figure*}

The real-time evaluation in this work is based on the BronchoGAN framework~\cite{soliman2025bronchogan}. BronchoGAN employs depth images as an intermediate representation for image-to-image translation. Input bronchoscopy images are first converted into depth maps, which are subsequently translated into synthetic bronchoscopy images using a conditional GAN~\cite{mirza2014cgan}. This intermediate depth representation helps to preserve anatomical structures while reducing appearance-specific variations across different bronchoscopy domains~\cite{soliman2025bronchogan}. In addition, anatomical consistency is enforced through bronchial orifice segmentation, which is incorporated as a training constraint in the original model~\cite{soliman2025bronchogan}. \Cref{img:pipeline} illustrates the overall architecture of the framework.

\subsection{Video acquisition and preprocessing}
Bronchoscopy video sequences are used as input for the evaluation pipeline. Since depth estimation and image translation operate on individual images, the videos are decomposed into single frames. Different frame rates and image resolutions are considered to investigate their influence on runtime performance and image quality. The extracted image frames are subsequently used as input for depth estimation.

\subsection{Depth estimation}
The extracted image frames are subsequently processed by depth estimation models to generate the depth representations required for image translation. Since depth estimation constitutes a major computational component of the pipeline, different variants of Depth-Anything-V2, including vits,
vitb, and vitl, are evaluated to investigate the influence of model complexity on runtime performance and synthesis quality. Furthermore, experiments with different input resolutions are conducted to analyze the trade-off between computational efficiency and visual quality. The resulting depth images are utilized as input for BronchoGAN.

\subsection{Image translation using BronchoGAN}
The generated depth images are processed by BronchoGAN to synthesize realistic bronchoscopy images. To ensure a fair comparison between different depth estimation models and input configurations, the same BronchoGAN architecture and parameters are used throughout all experiments. The synthesized images are subsequently evaluated regarding image quality and runtime performance.

\subsection{Runtime and quality evaluation}
The quality of the synthesized bronchoscopy images is evaluated using Fréchet Inception Distance (FID), Kernel Inception Distance (KID), Structural Similarity Index Measure (SSIM), Peak Signal-to-Noise Ratio (PSNR), and the Dice coefficient (on airway orifice segmentation, see~\cite{soliman2025bronchogan}). FID and KID are employed to assess the similarity between generated and reference image distributions, while SSIM and PSNR evaluate structural fidelity at the image level. Furthermore, the Dice coefficient is used to quantify the preservation of anatomical structures in the synthesized images.

Runtime evaluation is performed by measuring the processing time of the major stages within the pipeline. The workflow is divided into depth estimation and image translation, and the runtime of each stage is recorded separately to identify the primary computational bottlenecks. In addition to per-frame inference time, continuous video processing experiments are conducted to evaluate achievable frame rates and end-to-end latency under real-time conditions. Different Depth-Anything-V2 model variants are investigated to analyze the trade-off between image quality and runtime performance.

\section{Results and Discussion}
\label{sec:experiments}
All experiments were conducted on a laptop equipped with an Intel Core i9-14900HX CPU, an NVIDIA GeForce RTX 4070 Laptop GPU with 8 GB of VRAM, and 32 GB of system memory. The evaluation pipeline was implemented using PyTorch 2.6 with CUDA 12.4 acceleration enabled.

\subsection{Runtime evaluation}
\Cref{tab:runtime} presents the runtime performance of different Depth-Anything-V2 model variants. Measurements were performed on bronchoscopy videos from the Harvard public dataset~\cite{banach2022exvivo} and averaged across all evaluated sequences. The first frame of each video was excluded to avoid initialization overhead.
\begin{table}[t]
  \centering
  \small
  \setlength{\tabcolsep}{4.5pt}
  \begin{tabular}{@{}lrrrr@{}}
    \toprule
    Model & Depth (ms) & GAN (ms) & Total (ms) & FPS \\
    \midrule
    DA-V2-ViTS & 39.23 & 4.74 & 48.90 & 20.45 \\
    DA-V2-ViTB & 102.63 & 4.77 & 112.34 & 8.90 \\
    DA-V2-ViTL & 308.50 & 4.74 & 318.18 & 3.14 \\
    \bottomrule
  \end{tabular}
  \caption{Runtime performance of different Depth-Anything-V2 model variants.}
  \label{tab:runtime}
\end{table}

The results show that the runtime of the image translation component remains nearly constant across all configurations, with an average inference time of approximately 4.7 ms per frame. In contrast, the runtime of the depth estimation stage increases substantially with model size, rising from 39.23 ms for Depth-Anything-V2-ViTS to 102.63 ms for ViTB and 308.50 ms for ViTL. As a consequence, the achievable frame rate decreases from 20.45 FPS for ViTS to 8.90 FPS for ViTB and 3.14 FPS for ViTL. While the computational cost of the BronchoGAN image translation stage remains negligible, depth estimation accounts for approximately 80\%, 91\%, and 97\% of the total runtime for ViTS, ViTB, and ViTL, respectively. These results indicate that the overall runtime performance of the pipeline is dominated by the depth estimation stage, making the choice of depth model the primary factor affecting real-time feasibility.

\subsection{Image quality evaluation}
\begin{figure}[t]
  \centering
  \includegraphics[width=\linewidth]{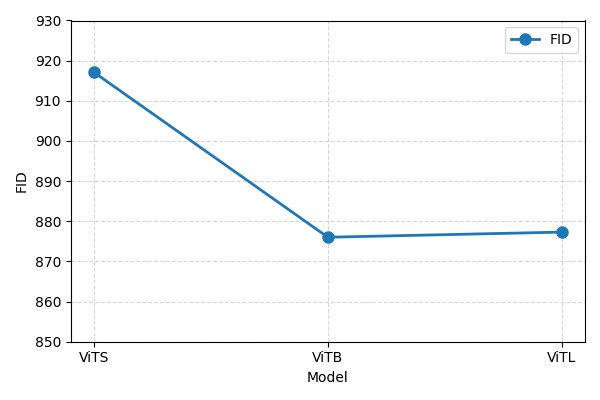}
  \caption{Comparison of FID scores obtained with different Depth-Anything-V2 model variants.}
  \label{img:fid}
\end{figure}

\begin{figure*}[t]
  \centering
  \includegraphics[width=0.82\textwidth]{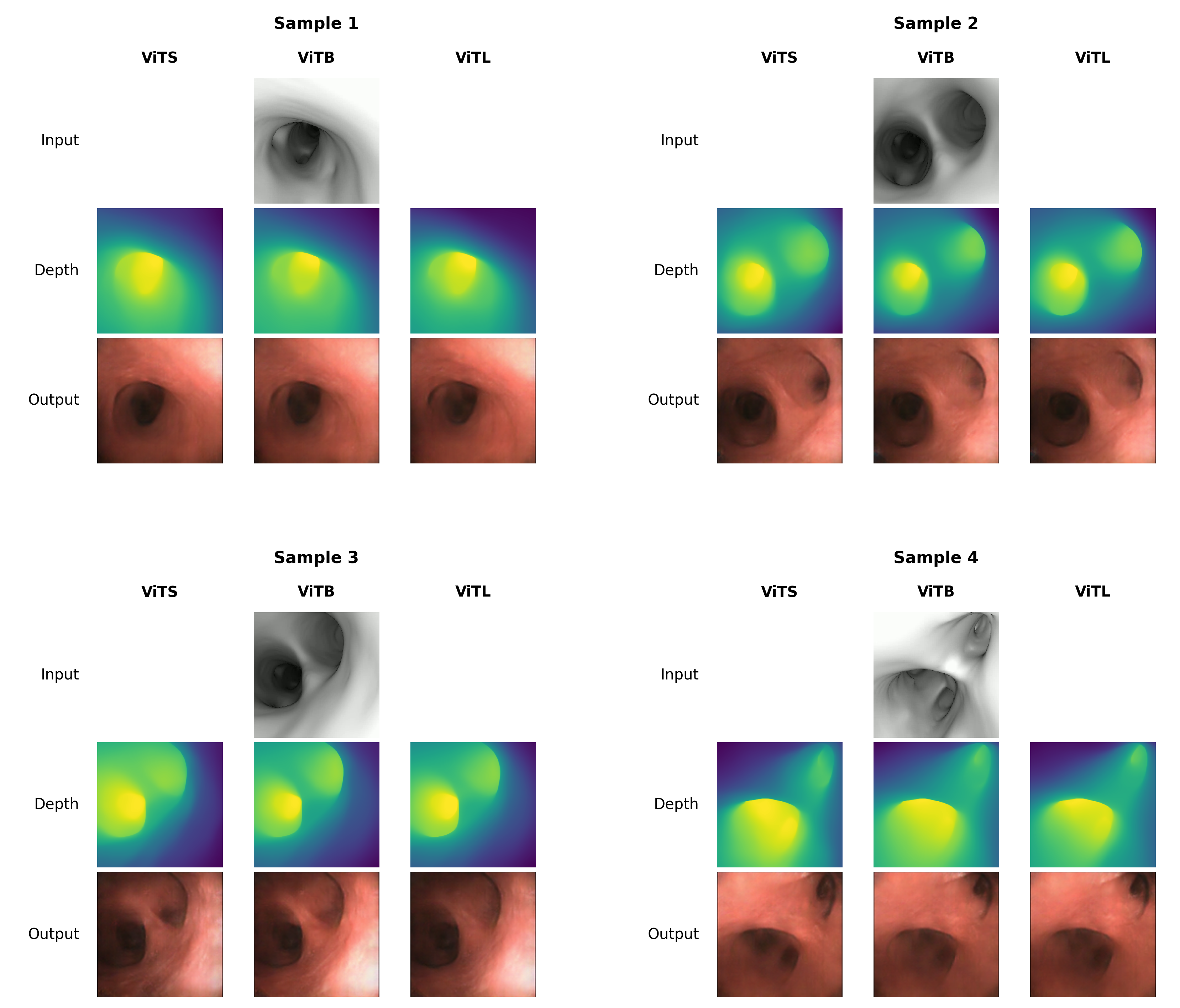}
  \caption{\textbf{Qualitative results} obtained using BronchoGAN with input from 3 different DepthAnything models: ViTS, ViTB and ViTL (small, medium and large).}
  \label{img:qualitative_samples}
\end{figure*}

Qualitative results are shown in \cref{img:qualitative_samples}. Quantitative results are shown in \cref{tab:quality} and \cref{img:fid} summarizes the image quality results obtained with different Depth-Anything-V2 model variants. Similar to the runtime evaluation, the reported values represent averages across three bronchoscopy videos.
\begin{table}[t]
  \centering
  \small
  \setlength{\tabcolsep}{3.5pt}
  \begin{tabular}{@{}lrrrrr@{}}
    \toprule
    Model & FID $\downarrow$ & KID $\downarrow$ & SSIM $\uparrow$ & PSNR $\uparrow$ & Dice $\uparrow$ \\
    \midrule
    DA-V2-ViTS & 917.06 & 0.951 & 0.1540 & 11.161 & 0.3427 \\
    DA-V2-ViTB & \textbf{876.02} & 0.884 & 0.1901 & 11.657 & 0.5208 \\
    DA-V2-ViTL & 877.30 & \textbf{0.861} & \textbf{0.1996} & \textbf{11.751} & \textbf{0.6726} \\
    \bottomrule
  \end{tabular}
  \caption{Image quality evaluation of different Depth-Anything-V2 model variants. Best results are shown in bold.}
  \label{tab:quality}
\end{table}

The distribution-based metrics reveal a general improvement in image quality with increasing depth model capacity. KID decreases steadily from ViTS to ViTL, indicating that the synthesized image distributions become progressively closer to the reference data. A similar tendency can be observed for FID, although the difference between ViTB and ViTL is comparatively small. These results suggest that improved depth estimation contributes to a more realistic appearance of the synthesized bronchoscopy images. A comparable trend is observed for the image-level and anatomical similarity metrics. Both SSIM and PSNR increase with model size, indicating improved preservation of structural image information. The most pronounced improvement can be observed for the Dice coefficient, which shows a substantial increase from ViTS to ViTL. This suggests that higher-capacity depth models provide more accurate geometric information that can be subsequently utilized by the image translation network to preserve anatomical structures more effectively.

Overall, the evaluated metrics indicate that image quality benefits from larger depth estimation models. While the improvements in distribution- and image-level similarity metrics become less pronounced for larger models, anatomical preservation continues to improve across all evaluated configurations.

\subsection{Quality-runtime trade-off}
\begin{figure}[t]
  \centering
  \includegraphics[width=\linewidth]{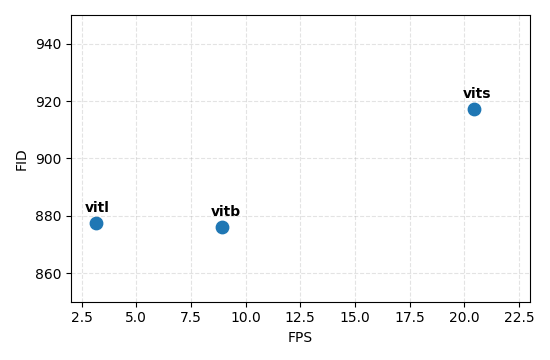}
  \caption{Quality-runtime trade-off.}
  \label{img:tradeoff}
\end{figure}

\Cref{img:tradeoff} combines the runtime and image quality results by relating the achievable frame rate to the corresponding FID score for each Depth-Anything-V2 model variant. As expected, a trade-off between image quality and computational performance can be observed.

The results reveal a clear trade-off between image quality and runtime performance. The lightweight ViTS model achieves the highest processing speed at 20.45 FPS, whereas ViTL reaches only 3.14 FPS. At the same time, larger depth estimation models generally produce higher-quality synthesized images, as reflected by improvements in KID, SSIM, PSNR, and Dice scores. A comparison of \cref{tab:runtime,tab:quality} shows that these quality improvements are accompanied by a substantial increase in computational cost. While image quality increases progressively from ViTS to ViTL, the achievable frame rate decreases by more than a factor of six. This indicates that the benefits of improved depth estimation must be balanced against the corresponding reduction in processing speed. Among the evaluated configurations, ViTS is the only model capable of maintaining a frame rate above 20 FPS and therefore satisfies the requirements of real-time operation. In contrast, ViTB and ViTL provide improved image quality at the cost of substantially reduced throughput. The choice of depth estimation model should therefore depend on the specific requirements of the intended application, particularly with respect to the balance between image quality and real-time performance. Additional experiments indicate that the runtime performance is affected primarily by the depth estimation stage. Variations in input frame rate had little influence on the per-frame processing time, while changes in input image resolution resulted in only minor runtime differences because all images were internally resized to a fixed resolution before depth estimation. Live camera experiments revealed an additional latency of approximately 50 ms during end-to-end operation. Such latency is generally considered acceptable for interactive visualization systems and suggests that the proposed pipeline is suitable for real-time bronchoscopy scenarios.

\section{Conclusion}
\label{sec:conclusion}
In this work, we presented a runtime-oriented evaluation of BronchoGAN for real-time bronchoscopy image synthesis. A complete processing pipeline consisting of depth estimation using Depth-Anything-V2, image translation with BronchoGAN, and quantitative runtime and image quality evaluation was implemented and analyzed. Different depth estimation model variants were investigated to assess their impact on image quality and computational performance. The experimental results showed that depth estimation constitutes the dominant computational component of the pipeline, whereas the runtime contribution of the image translation stage remains comparatively small. Larger depth estimation models generally improved image quality, particularly with respect to anatomical structure preservation, but also resulted in substantially higher computational cost and lower frame rates. Among the evaluated configurations, ViTS was the only model capable of maintaining real-time performance above 20 FPS, while ViTB and ViTL provided improved image quality at the expense of reduced throughput. These findings highlight the trade-off between image quality and runtime performance and demonstrate that real-time bronchoscopy image synthesis is feasible when lightweight depth estimation models are employed. Future work will focus on reducing end-to-end latency and investigating more efficient depth estimation approaches to further improve image quality while maintaining real-time performance.

{
  \small
  \nocite{goodfellow2014gan} 
  \bibliographystyle{ieeenat_fullname}
  \bibliography{main}
}

\end{document}